\documentclass[10pt,twocolumn,letterpaper]{article}
\PassOptionsToPackage{table}{xcolor}
\usepackage[pagenumbers]{cvpr}

\usepackage{url,caption,amssymb,booktabs,graphicx,calc,multirow,makecell,pifont}
\usepackage{algorithm,algpseudocode,amsmath,amsfonts,tabularx,array}
\usepackage{pgfplots}
\definecolor{cvprblue}{rgb}{0.21,0.49,0.74}
\definecolor{linkblue}{rgb}{0.21,0.49,0.74}
\definecolor{primaryblue}{HTML}{1F4E79}
\definecolor{softblue}{HTML}{EBF1F5}
\definecolor{customblue}{HTML}{4D9FA3}
\definecolor{commentgray}{RGB}{128,128,128}
\usepackage[breaklinks,colorlinks,allcolors=cvprblue]{hyperref}

\title{%
  \raisebox{-0.1em}{\includegraphics[height=0.9em]{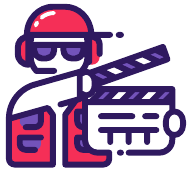}}\,CineDive: Learning Cinematic Language\\
  from References for Multi-Shot Video Creation}
\author{%
  Chubin Chen$^{1}$\quad Yang Jin$^{2*}$\quad Kaixing Yang$^{3}$\quad
  Weilun Feng$^{4}$\quad Kun Xu$^{2*}$\quad Dan Xu$^{5\dagger}$}
\newcommand{\CineDiveAffiliations}{%
  $^{1}$Tsinghua University\quad $^{2}$Peking University\quad $^{3}$Renmin University of China\\
  $^{4}$Institute of Computing Technology, Chinese Academy of Sciences\\
  $^{5}$The Hong Kong University of Science and Technology}
\newcommand{\CineDiveAuthorNotes}{%
  $^{*}$Project leader\qquad $^{\dagger}$Corresponding author}
\hypersetup{
  pdftitle={CineDive: Learning Cinematic Language from References for Multi-Shot Video Creation},
  pdfauthor={Chubin Chen, Yang Jin, Kaixing Yang, Weilun Feng, Kun Xu, Dan Xu}
}

\makeatletter
\newcommand{\CineDiveTitle}{%
  \begingroup\centering
  {\Large\bfseries \@title\par}
  \medskip
  {\large \@author\par}
  \medskip
  {\normalsize \CineDiveAffiliations\par}
  {\small \CineDiveAuthorNotes\par}
  \endgroup}
\makeatother

\pgfplotsset{compat=1.18}
\definecolor{suppblue}{HTML}{1F4E79}
\definecolor{algcommentgray}{HTML}{606060}
\definecolor{basebar}{HTML}{9AAAB6}
\definecolor{oursbar}{HTML}{267D72}
\newcommand{\suppmodel}{\textsc{CineDive}}
\newcommand{\suppflowloss}{\mathcal{L}_{\mathrm{FM}}}
\DeclareCaptionType{procedure}[Algorithm][List of Algorithms]
\newcommand{\algorithmstage}[1]{%
  \Statex%
  {\setlength{\fboxsep}{1.2pt}%
    \colorbox{black!8}{%
      \makebox[\dimexpr\linewidth-2\fboxsep\relax][l]{%
        \textcolor{algcommentgray}{\textit{// #1}}}}}}

\newcommand{\preferencepanel}[6]{%
\begin{tikzpicture}
  \begin{axis}[
    title={#1}, title style={font=\small\bfseries},
    width=0.43\textwidth, height=1.15in,
    ymin=0, ymax=55, xmin=0.5, xmax=5.5,
    xtick={1,2,3,4,5}, xticklabels={SD+I2V,CT,MSM,HC,Ours},
    ytick={0,20,40}, yticklabels={0\%,20\%,40\%},
    tick label style={font=\footnotesize},
    axis x line*=bottom, axis y line*=left, tick align=outside,
    ymajorgrids=true, grid style={black!13}, bar width=13pt,
    point meta=y, nodes near coords={\pgfmathprintnumber[fixed,precision=1]{\pgfplotspointmeta}\%},
    every node near coord/.append style={font=\scriptsize,text=black},
    enlarge x limits=false
  ]
    \addplot+[ybar,mark=none,draw=none,fill=basebar] coordinates {(1,#2) (2,#3) (3,#4) (4,#5)};
    \addplot+[ybar,mark=none,draw=none,fill=oursbar] coordinates {(5,#6)};
  \end{axis}
\end{tikzpicture}%
}

\begin{document}
\twocolumn[{%
    \CineDiveTitle
    \medskip
    \centering
        \includegraphics[width=0.925\textwidth]{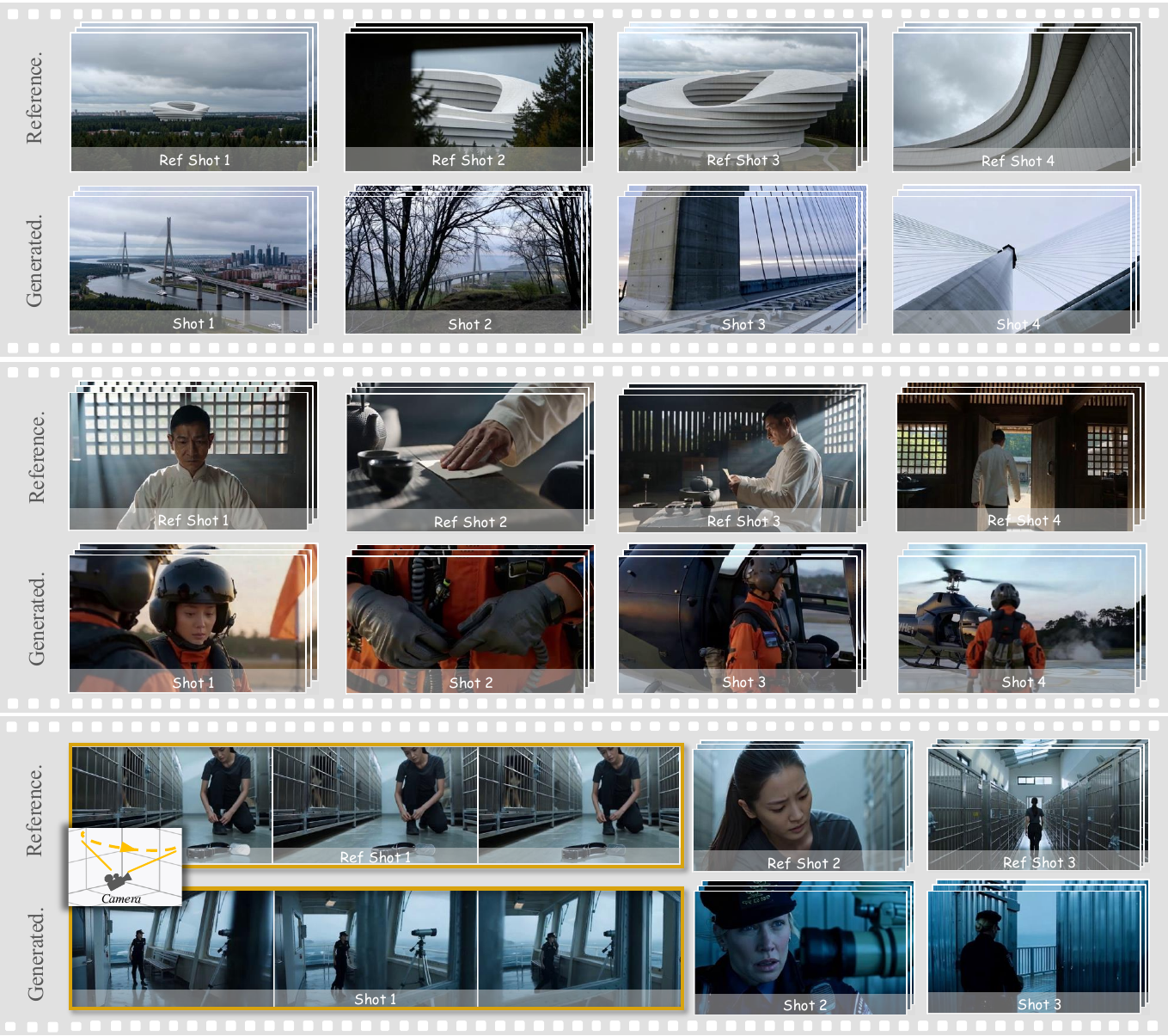}
        \captionsetup{hypcap=false}
        \captionof{figure}{
            \textbf{Following reference cinematic language for multi-shot video creation.}
            Given a reference video specifying cinematic language and
            a target screenplay describing the desired narrative,
            \textsc{CineDive} generates a coherent multi-shot sequence
            with matching viewpoint, framing, camera motion, and
            narrative pacing across new subjects and scenes.
            The generated shots align with the reference in shot
            composition and cut timing, while maintaining subject
            identity and visual continuity across shot boundaries.
        }
        \label{fig:teaser}
    \par\medskip
}]

\begin{abstract}

Cinematic multi-shot video generation requires both holistic control over cinematic language and versatile support for diverse creation modes.
Existing methods largely rely on textual prompts or condition-specific modules, making it difficult to convey complex directorial intent and flexibly accommodate partially observed footage.
To address these limitations, we introduce \textnormal{\textsc{CineDive}}, a unified framework for reference-guided multi-shot video creation.
\textnormal{\textsc{CineDive}} leverages in-context learning through a Mixture-of-Transformers (MoT) architecture, where reference and target video streams interact via contextual attention to infer the reference's cinematography and narrative pacing for the target screenplay.
To further support flexible creation, we propose frame-wise flow timestep conditioning, which independently manages per-frame noise levels according to assigned flow timesteps, seamlessly integrating target observations at arbitrary temporal positions.
Extensive experiments demonstrate that \textnormal{\textsc{CineDive}} outperforms existing methods in cinematography adherence, narrative pacing alignment and visual quality, providing a unified solution for versatile multi-shot creation modes.
The project page is available at \url{https://trubeen.github.io/CineDive-site/}.
\end{abstract}

\section{Introduction}

Recent advances in diffusion-based~\citep{s2g,d2align,e2po,latentreward,miga} video generation~\citep{stablevideo,wan22,seedance20} have substantially improved visual fidelity, motion realism, and semantic alignment, enabling the synthesis of high-quality single-shot clips from textual descriptions.
Building on this progress, recent work has extended video generation beyond isolated clips toward multi-shot sequences, opening new possibilities for film and short-form drama production~\citep{holocine,multishotmaster,mask2dit,onestory,shotdirector,cinetrans,shotadapter, echoshot}.
To elevate immersion and expressiveness in professional filmmaking, directors orchestrate individual shots through cinematic language to establish atmosphere, guide viewer attention, and shape emotional responses.
An ideal generative framework should therefore faithfully express such cinematic language by seamlessly integrating within-shot cinematography with cross-shot narrative pacing, rather than merely synthesizing a sequence of visually coherent clips.
At the same time, real-world cinematic creation demands accommodating diverse creation modes, where creators may synthesize a sequence from scratch, extend existing footage, or complete missing segments between observed clips~\citep{vace,videocanvas}.
Accordingly, these requirements point to two complementary core capabilities:
\textbf{(1) holistic control over cinematic language}, which unifies within-shot cinematography (framing, viewpoint and camera motion) with cross-shot narrative pacing (shot count, duration and transitions); and
\textbf{(2) flexible temporal generation}, which supports
diverse creation modes, including generation from scratch,
continuation, and completion, within a single framework.

Regarding the first capability, existing controllable generation methods~\citep{animatediff,controlvideo} provide only partial support.
Text-driven multi-shot models allow users to describe individual shots, but translating complex directorial intent into prompts rarely ensures precise execution~\citep{moviedreamer,videostudio}.
Additional conditions, such as reference images~\citep{videobooth}, motion trajectories~\citep{cameractrl, motionctrl,recammaster}, and cut timing constraints~\citep{shotadapter}, provide more direct control over specific visual attributes, yet remain largely unexplored for multi-shot sequences.
Furthermore, attempting to express rich cinematic language by piecing together specialized control modules often introduces conflicting control signals and system complexity, making configuration cumbersome for creators.
A promising alternative is reference-guided multi-shot video generation.
Camera cloning takes an initial step in this direction by reproducing camera motion from reference footage, reducing the need for manual trajectory specification~\citep{camclonemaster,motionmaster,recapture,motionclone}.
However, explicit trajectory extraction adds preprocessing overhead, and cross-scene scale differences can undermine motion transfer.
More fundamentally, camera motion is only one aspect of cinematic language; cloning it alone fails to capture the full coordination of within-shot cinematography and cross-shot narrative pacing.
This motivates a perspective shift: existing film works naturally demonstrate how cinematography and narrative pacing work together across shots, offering an intuitive demonstration of directorial intent without combining separate condition-specific controls.
A more comprehensive approach should therefore interpret the reference video as an integrated visual context to guide the holistic cinematic language of the entire generated shot sequence.

Regarding the second capability, a practical creation framework must accommodate diverse creation modes with flexible target content controls.
In practical scenarios, available target content may be provided at arbitrary temporal positions~\citep{vace,videocanvas}.
Depending on these observations, the model may need to generate a sequence from scratch, extend an initial clip, or complete missing shots between observed frames, all while faithfully preserving the cinematic language demonstrated by the reference video.
However, most multi-shot generative models are tailored for specific tasks, such as text-to-video or image-to-video generation.
While staged keyframe-to-video pipelines~\citep{stage, captain, storydiffusion,videogenofthought} accept keyframe conditions, independently synthesizing individual shots compromises cross-shot coherence.
On the other hand, holistic sequence modeling methods improve global consistency~\citep{holocine,multishotmaster,echoshot,cinetrans,shotadapter}, but their rigid formulations cannot easily accommodate partially observed content.
These limitations highlight the need for a flexible conditioning mechanism that supports diverse temporal arrangements within a single model.

These considerations raise a central question:
\emph{Can a single model learn holistic cinematic language from a reference video while flexibly accommodating arbitrary target observations across versatile creation modes?}

To answer this question, we introduce \textsc{CineDive}, a unified framework for reference-guided multi-shot video creation.
To enable reference-guided directorial control, we leverage the in-context learning capabilities of Diffusion Transformers~\citep{dit} through a Mixture-of-Transformers (MoT) architecture.
By jointly modeling the reference and target video streams via contextual attention, \textsc{CineDive} infers the reference's cinematography and narrative pacing as visual guidance to direct the target sequence specified by the screenplay.
To support flexible creation, we propose frame-wise flow timestep conditioning, which independently represents the generation state of each target frame according to its assigned diffusion timestep.
This design naturally accommodates target observations at arbitrary temporal positions, unifying generation from scratch, video continuation, and missing-clip completion within a single model.

Our main contributions are summarized as follows:
\begin{itemize}
    \item We introduce \textsc{CineDive}, a MoT-based framework that captures holistic cinematic language by unifying within-shot cinematography and cross-shot narrative pacing from a reference video through in-context interactions.
    \item We propose a frame-wise flow timestep conditioning mechanism that independently manages per-frame generation states, enabling flexible multi-shot creation modes including generation from scratch, video continuation, and missing-clip completion.
    \item Extensive experiments demonstrate that \textsc{CineDive} achieves superior multi-shot coherence, reference adherence, and visual quality compared to existing methods.
\end{itemize}

\begin{figure*}[t]
    \centering
    \includegraphics[width=0.95\linewidth]{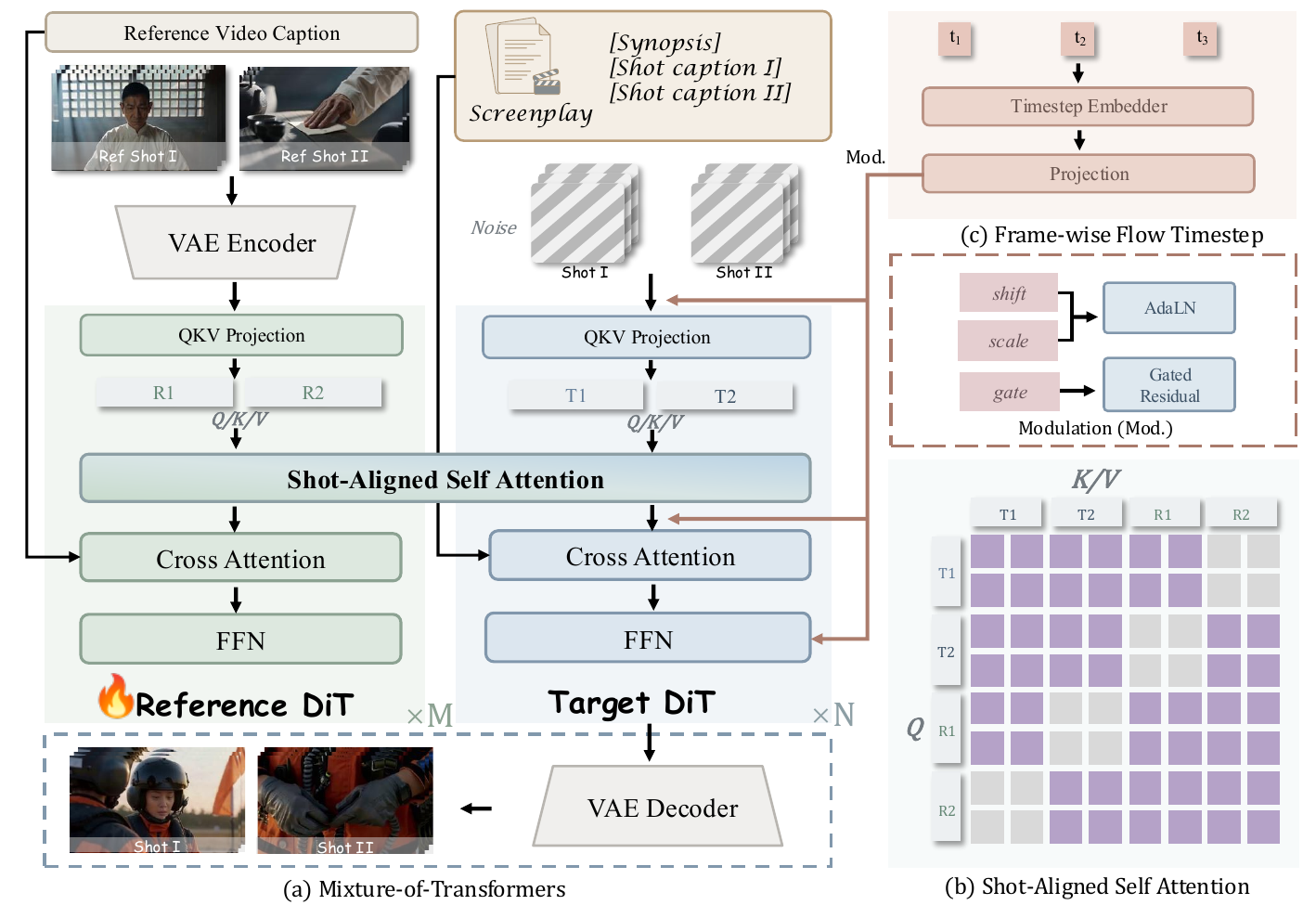}
    \caption{
        \textbf{Overview of \textsc{CineDive}.}
        The target sequence is processed by the full target DiT with $N$ blocks, while the reference video is processed by a reference DiT initialized from $M$ selected blocks of the target DiT.
        \textbf{(a) MoT} enables in-context interactions between the reference and target streams, allowing the target to draw on cinematography and narrative pacing.
        \textbf{(b) Shot-Aligned Self Attention} associates each target shot with its corresponding reference shot while preserving global interactions among target tokens.
        \textbf{(c) Frame-wise Flow Timestep} independently modulate target frames, enabling flexible conditioning for generation, continuation, and completion.
    }
    \label{fig:method}
\end{figure*}

\section{Related Work}

\paragraph{Multi-Shot Video Generation.}
Multi-shot video generation aims to synthesize distinct shots while maintaining coherent subjects, scenes, and narrative progression.
Existing approaches can be broadly divided into staged pipelines and native multi-shot models.
Staged pipelines decompose the process into script planning, consistent keyframe generation, and independent shot synthesis~\citep{videogenofthought,stage,storydiffusion,captain}.
Although this formulation naturally accommodates multiple keyframes, its performance is constrained by the quality of intermediate results: errors may propagate between stages, and limited interaction among independently generated shots can weaken cross-shot consistency.
Native approaches instead model multiple shots within a single generative process, allowing information to be shared across the entire sequence~\citep{shotadapter,cinetrans,holocine,multishotmaster,echoshot}.
While such joint modeling generally improves cross-shot coherence, these methods predominantly operate under text-to-video or image-to-video formulations and are not readily applicable to extending or completing partially observed sequences~\citep{videocanvas}.
Beyond coherence, constructing a compelling cinematic narrative requires expressive control over cinematic language.
Existing methods generally provide dedicated controls for particular functions, such as shot arrangement~\citep{shotadapter}, transition timing, subject consistency~\citep{multishotmaster}, and customized content~\citep{echoshot}.
Although effective for their respective purposes, these designs rely on attribute-specific conditions or components.
Extending them toward holistic cinematic control would require coordinating multiple specialized mechanisms, introducing additional training and compatibility costs while increasing the specification burden on users.
Consequently, existing methods remain limited in providing a unified means of expressing how camera behavior, framing, shot timing, transitions, and narrative events should work together across a sequence.

\paragraph{Reference-guided Video Generation.}
Reference-guided video generation offers an alternative to combining specialized controllers for individual attributes by using visual examples to communicate desired behavior.
Existing approaches primarily focus on motion customization~\citep{motiondirector,motionclone} and camera-centric control~\citep{camclonemaster, recapture}.
However, these approaches commonly introduce additional trajectory-estimation steps and remain sensitive to scene structure differences between reference and target videos.
More fundamentally, existing methods isolate predefined attributes (e.g., motion or camera poses) from the reference rather than leveraging the video signal as a whole, thereby capturing only selected aspects of cinematic language—a limitation that becomes pronounced in multi-shot generation where camera behavior, framing, cut timing, and transitions must be tightly coordinated.
Taking a novel perspective, \textsc{CineDive} treats the reference video as an integrated visual context through in-context learning to capture cinematic language, jointly modeling cinematographic patterns and shot organization across sequences.

\section{Methodology}
\label{sec:method}

In this section, we first formalize the problem under arbitrary
target observations (\textbf{Sec.}~\ref{sec:problem_formulation}), then
introduce the Mixture-of-Transformers (MoT) architecture for
in-context cinematic language learning
(\textbf{Sec.}~\ref{subsec:icl_cinematic_language}) and frame-wise flow
timestep conditioning for flexible temporal generation
(\textbf{Sec.}~\ref{subsec:framewise_timesteps}).
The overall framework is illustrated in \textbf{Fig.}~\ref{fig:method},
with the detailed algorithm provided in Appendix~\ref{supp:algorithm}.

\subsection{Problem Formulation}
\label{sec:problem_formulation}

Reference-guided multi-shot video creation aims to synthesize target video sequences with rich \textbf{cinematic language}, transferring both \emph{cinematography} and \emph{narrative pacing} from a reference video (\textbf{Fig.}~\ref{fig:teaser}).
Specifically, \emph{cinematography} defines visual framing (framing, viewpoint and camera motion), whereas \emph{narrative pacing} controls temporal structure (shot count, shot duration, cut timing, and transition patterns).
Let $\mathcal{V}^{r} = \{\mathcal{V}^{r}_{i}\}_{i=1}^{N}$ and $\mathcal{V}^{t} = \{\mathcal{V}^{t}_{i}\}_{i=1}^{N}$ denote the reference and target videos, respectively, each consisting of $N$ shots.
The target video content is specified by a screenplay $\mathcal{P} = \{p_{0},p_{1},\ldots,p_{N}\}$, where $p_{0}$ provides the narrative synopsis and $p_{i}$ describes the detailed content of the $i$-th target shot.

Beyond expressing such cinematic language from scratch, a practical creation framework must accommodate \textbf{diverse temporal generation modes} such as video continuation and missing-clip completion.
To this end, we incorporate target observations provided at arbitrary temporal positions, denoted by $\mathcal{O} = \{(f,\mathbf{x}_{f})\mid f\in\Omega\}$, where $\Omega$ is the set of observed frame indices and $\mathbf{x}_{f}$ represents the observed content at frame $f$.
When generating entirely from scratch, $\Omega=\varnothing$.
Otherwise, $\mathcal{O}$ can represent an initial video segment for continuation, isolated keyframes, or sparse clips for completion.
The model must therefore integrate these observations according to their temporal positions while synthesizing the remaining content coherently.
Formally, we formulate reference-guided multi-shot video creation as learning the conditional distribution $p_{\theta}(\mathcal{V}^{t} \mid \mathcal{V}^{r}, \mathcal{P}, \mathcal{O})$.
The resulting sequence should realize the narrative specified by $\mathcal{P}$, preserve the observed target content in $\mathcal{O}$, and faithfully emulate the cinematography and narrative pacing demonstrated by $\mathcal{V}^{r}$.

\subsection{In-Context Learning of Cinematic Language}
\label{subsec:icl_cinematic_language}

To capture rich cinematic language, separately extracting camera trajectories and independently specifying shot composition or transitions easily disrupts inter-shot relationships.
In-context learning in language modeling offers a promising alternative, demonstrating the ability to capture complex patterns directly from contextual demonstrations without explicit rule decomposition~\citep{language,garg2022can,deepseek}.
Encouragingly, this paradigm is beginning to emerge in video generation, where recent video diffusion transformers (DiTs) leverage contextual interactions with reference demonstrations to capture complex visual patterns~\citep{vfxmaster,bagel}.
Since the DiT excel at capturing such rich contextual interactions, our key insight is that \textit{a Mixture-of-Transformers (MoT) architecture enables in-context learning across video streams, naturally acquiring cinematic language without piecing together condition-specific controls.}

\noindent\textbf{MoT Architecture.}
Building on this principle, \textsc{CineDive} employs an MoT framework to jointly model the reference and target streams within the DiT backbone.
Rather than converting the reference into explicit parameters, the model directly infers coordinated cinematography and narrative pacing through contextual interactions to guide target generation.
As illustrated in \textbf{Fig.~\ref{fig:method} (a)}, \textsc{CineDive} consists of a reference DiT and a target DiT.
The reference DiT is initialized from the pretrained multi-shot DiT, with $M$ of its $N$ blocks ($M<N$) selected to form the reference stream for efficiency.
The target stream retains the pretrained DiT's multi-shot generation capability, while the reference stream learns to encode cinematic context from the reference video.
Specifically, the reference stream processes the reference video alongside its caption, while the target stream synthesizes the target video conditioned on the screenplay $\mathcal{P}$.
To organize target generation according to the screenplay, we partition the target tokens $\mathcal{V}^{t}$ into shot-wise groups $\{\mathcal{V}^{t}_{i}\}$ according to the desired shot boundaries.
On the target stream, a cross-attention mask allows each target shot $\mathcal{V}^{t}_{i}$ to attend to the sequence synopsis $p_{0}$ and its corresponding shot description $p_{i}$, while $p_{0}$ remains visible throughout the target sequence to maintain narrative context.
This explicit assignment between temporal token intervals and shot descriptions determines where each shot begins and ends, providing control over shot duration and establishing the temporal structure for narrative pacing.

\noindent\textbf{Shot-Aligned Self Attention.}
Given this screenplay-defined shot structure, we further establish shot-wise correspondence with the reference video so that each target shot draws cinematic context from its corresponding reference shot (\textbf{Fig.~\ref{fig:method} (b)}).
The reference and target streams retain their own projections and interact through joint self-attention.
At layer $l$, the projected tokens from the two streams are concatenated as
$\mathbf{Q}_{l}=[\mathbf{Q}^{t}_{l};\mathbf{Q}^{r}_{l}]$,
$\mathbf{K}_{l}=[\mathbf{K}^{t}_{l};\mathbf{K}^{r}_{l}]$, and
$\mathbf{V}_{l}=[\mathbf{V}^{t}_{l};\mathbf{V}^{r}_{l}]$.
During training, we use the known reference shot boundaries to construct an asymmetric shot-aligned attention mask $\mathbf{M}$:
\begin{equation}
\mathbf{M}_{qk} =
\begin{cases}
    0, & q\in\mathcal{V}^{t}_{i}, \ 
         k\in\mathcal{V}^{t}\cup\mathcal{V}^{r}_{i},\\
    0, & q\in\mathcal{V}^{r}_{i}, \ 
         k\in\mathcal{V}^{t}_{i}\cup\mathcal{V}^{r},\\
    -\infty, & \text{otherwise}.
\end{cases}
\label{eq:shot_aware_mask}
\end{equation}
The resulting joint self-attention is formulated as
\begin{equation}
    \mathbf{A}_{l}
    =
    \operatorname{Attention}
    \left(
        \mathbf{Q}_{l},
        \mathbf{K}_{l},
        \mathbf{V}_{l};
        \mathbf{M}
    \right).
\label{eq:joint_attention}
\end{equation}
This design preserves full interactions within each stream while restricting cross-stream interactions to corresponding shots.
Queries from the $i$-th target shot $\mathcal{V}^{t}_{i}$ can access all target tokens but retrieve reference guidance only from $\mathcal{V}^{r}_{i}$; symmetrically, queries from $\mathcal{V}^{r}_{i}$ can access all reference tokens while interacting only with the corresponding target shot $\mathcal{V}^{t}_{i}$.
In this way, each target shot receives the appropriate reference context without disrupting sequence-level interactions within either stream.

\subsection{Flexible Creation via Frame-Wise Timesteps}
\label{subsec:framewise_timesteps}

To enable flexible temporal generation, the model must flexibly accommodate diverse target observations in $\mathcal{O}$.
Conventional flow models assign a single shared timestep to all sequence frames, making it impossible to explicitly distinguish newly synthesized target shots from observed historical shots or anchor keyframes provided by creators.
Recent advances in sequence and video models explore non-uniform, frame-dependent timestep and noise modulations, demonstrating that assigning flexible denoising states across temporal dimensions greatly enhances sequence controllability~\citep{history,diffusionforcing,rolling,pusa,progressive}.
Building on this principle, we introduce frame-wise flow timestep conditioning (\textbf{Fig.~\ref{fig:method}    (c)}) to independently specify the generation state of each frame. Specifically, at denoising step $k$, the global flow timestep $t_k$ for frame $f$ is modulated by a multiplier $m_f \in [0,1]$ via $t_{k,f} = m_f t_k$. For an observed latent frame $\mathbf{z}^{0}_{f}$, its noisy representation is formulated as:
\begin{equation}
    \mathbf{z}_{k,f} = \alpha(t_{k,f})\mathbf{z}^{0}_{f} + \sigma(t_{k,f})\boldsymbol{\epsilon}_{f}, \qquad \boldsymbol{\epsilon}_{f} \sim \mathcal{N}(\mathbf{0},\mathbf{I}),
\label{eq:framewise_noising}
\end{equation}
where $\alpha(\cdot)$ and $\sigma(\cdot)$ govern the flow noise schedule. Each $t_{k,f}$ is independently embedded to derive shift, scale, and gate parameters $(\mathbf{b}_{k,f}, \mathbf{s}_{k,f}, \mathbf{g}_{k,f}) = \operatorname{Proj}(\operatorname{TEmbed}(t_{k,f}))$, yielding frame-level AdaLN modulation:
\begin{equation}
    \operatorname{AdaLN}_{k,f}(\mathbf{h}_{k,f}) = \left(1+\mathbf{s}_{k,f}\right) \odot \operatorname{LN}(\mathbf{h}_{k,f}) + \mathbf{b}_{k,f}.
\label{eq:framewise_adaln}
\end{equation}
Through this mechanism, the target DiT directly perceives local generation states from $t_{k,f}$, while the reference stream maintains a fixed timestep $t_{\mathrm{ref}}$ for stable context. The multiplier vector $\mathbf{m} = [m_{1},\ldots,m_{F}]$ serves as a unified control interface: unobserved shots undergo full flow denoising ($m_f=1.0$), whereas observed shots or anchor keyframes remain fully clean ($m_f=0.0$). By configuring $\mathbf{m}$, a single model seamlessly handles generation from scratch, video continuation, and missing-clip completion while preserving context consistency under reference guidance.

\begin{figure*}[t]
\centering
\includegraphics[width=\linewidth]{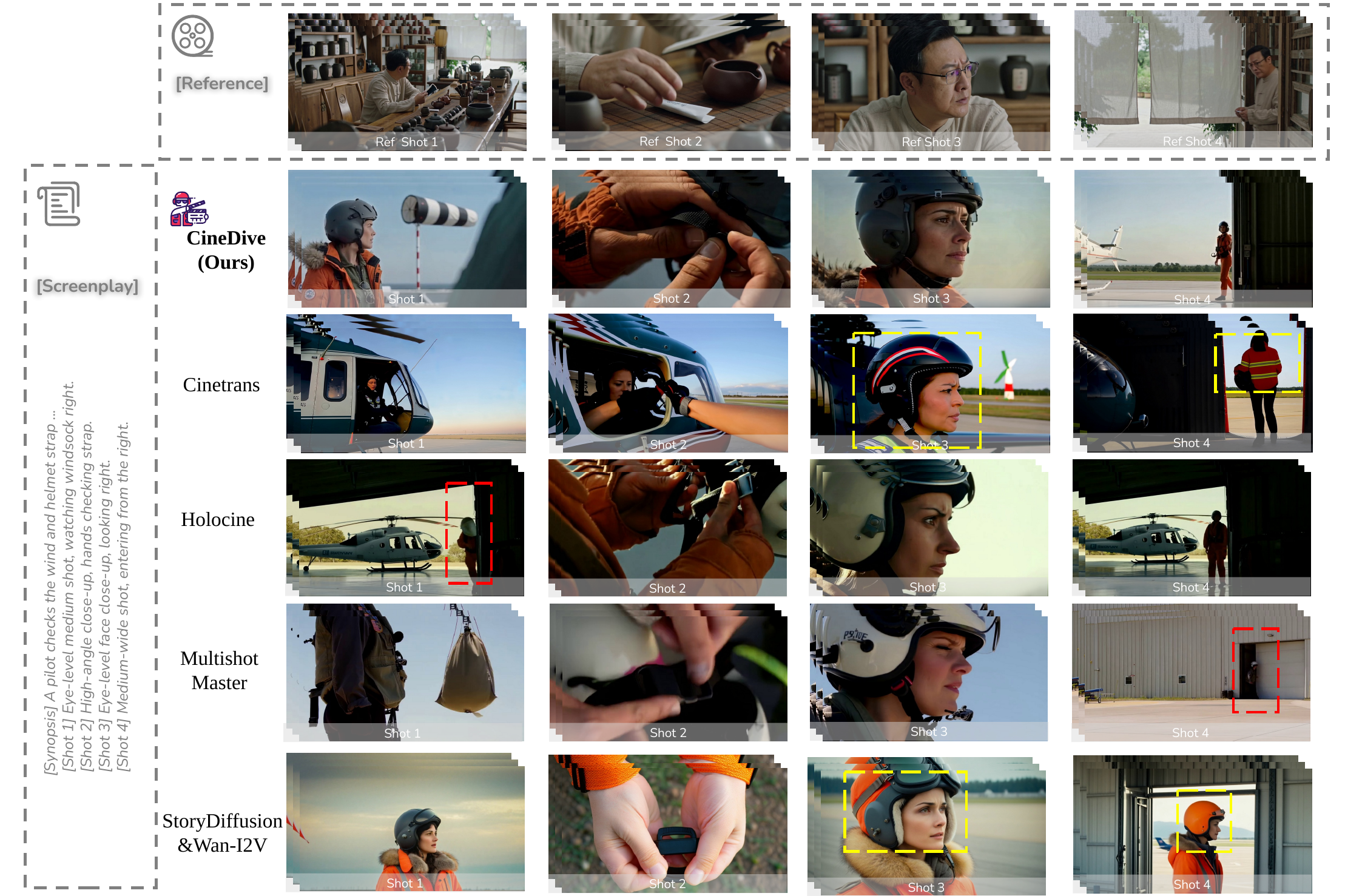}
\caption{\textbf{Qualitative comparison.} Given a target screenplay and a reference video, \textsc{CineDive} faithfully captures reference cinematography and narrative pacing while preserving overall visual coherence, outperforming competing methods. Failures in baseline results are highlighted by \textcolor{yellow!80!black}{yellow} boxes for cross-shot inconsistencies and \textcolor{red!80!black}{red} boxes for deviations from the reference's cinematic language.}
\label{fig:qualitative_modes}
\end{figure*}

\section{Experiments}
\label{sec:experiments}

\subsection{Dataset and Implementation}
\label{subsec:dataset_and_implementation}

\paragraph{Dataset Construction.}
Learning reference-guided cinematic control requires paired multi-shot sequences that share underlying cinematic language while depicting distinct narrative content.
To this end, we construct a high-quality multi-shot video dataset comprising approximately $50\text{K}$ reference--target pairs, with each sequence consisting of $2$ to $5$ shots.
The dataset covers diverse framing, viewpoints, camera motions, and temporal cut rhythms.
To build paired training data, we aggregate real-world multi-shot cinematic clips from feature movies~\citep{ moviebench} and segment them according to shot boundaries.
We then leverage a state-of-the-art model, Seedance2.0~\citep{seedance20}, to generate corresponding target sequences.
In this process, we substitute the original subjects, actions, and environments in the prompt while preserving the underlying shot structure, camera behavior, and transition patterns.
Pairs with inconsistent shot boundaries, severe visual artifacts, or identity leakage from the reference video are systematically filtered out.
Each video is annotated using Qwen3-VL~\citep{qwen3} with a narrative synopsis $p_{0}$ and detailed shot-level descriptions $p_{i}$ for each shot $i$.

\begin{table*}[t]
\centering
\caption{\textbf{Quantitative comparison.} We evaluate performance across \textbf{cinematic language}, \textbf{visual consistency}, and \textbf{aesthetic quality} against state-of-the-art baselines. ($\uparrow$: higher is better. Bold/underline indicate best/second-best. \ding{55}: unsupported conditioning.)}
\label{tab:main_quantitative}
\small
\resizebox{0.95 \linewidth}{!}{%
\setlength{\tabcolsep}{3.5pt}
\begin{tabular}{l c c c c c c c}
\toprule
\multirow{2}{*}{\textbf{Method}} 
& \multicolumn{3}{c}{\textbf{Cinematic Language} $\uparrow$} 
& \multicolumn{3}{c}{\textbf{Visual Consistency} $\uparrow$} 
& \multicolumn{1}{c}{\textbf{Quality} $\uparrow$} \\
\cmidrule(lr){2-4} \cmidrule(lr){5-7} \cmidrule(l){8-8}
& \textbf{Cine. Adhere.} 
& \textbf{Edit. Align.} 
& \textbf{Rhythm.} 
& \textbf{Intra-shot} 
& \textbf{Inter-shot} 
& \textbf{Observed-ctx} 
& \textbf{Aes. Score} \\
\midrule

\rowcolor{gray!12}
\multicolumn{8}{l}{\textbf{\textit{Staged Keyframe Pipeline}}} \\
StoryDiffusion + Wan-I2V ~\citep{storydiffusion}
& 0.631 & 0.615 & 0.361 
& 0.775 & 0.383 & \underline{0.432} & 5.15 \\
\midrule

\rowcolor{gray!12}
\multicolumn{8}{l}{\textbf{\textit{Native Multi-Shot Modeling}}} \\
CineTrans ~\citep{cinetrans}
& 0.449 & 0.159 & 0.449 
& 0.755 & \textbf{0.614} & \ding{55} & \underline{5.24} \\

MultiShotMaster ~\citep{multishotmaster}
& 0.768 & 0.810 & \underline{0.875} 
& \underline{0.780} & 0.425 & 0.391 & 5.01 \\

HoloCine ~\citep{holocine}
& \underline{0.795} & \underline{0.873} & 0.865 
& \textbf{0.794} & 0.478 & \ding{55} & 4.99 \\
\midrule

\textbf{\textsc{CineDive} (Ours)} 
& \textbf{0.844} 
& \textbf{0.889} 
& \textbf{0.908} 
& \textbf{0.794} 
& \underline{0.491} 
& \textbf{0.573} 
& \textbf{5.28} \\
\bottomrule
\end{tabular}%
}
\end{table*}

\paragraph{Training Strategy.}
\textsc{CineDive} builds upon the Wan2.2~\citep{wan22} architecture as its backbone and adopts a two-stage training strategy using the constructed multi-shot dataset.
In Stage I, we adapt the backbone via LoRA to support multi-shot generation under versatile creation modes.
During training, we sample observation sets $\mathcal{O}$ by varying target content visibility, allowing either entire shots or arbitrary frames within shots to be observed, alongside unobserved sequences ($\mathcal{O}=\varnothing$).
Observed and noisy regions are modulated using frame-wise flow timesteps under a unified objective.
In Stage II, we introduce the reference stream to enable in-context guidance.
It is constructed as a depth-distributed partial replica initialized from uniformly spaced layers of the target DiT, resulting in one-quarter of its depth.
We optimize only the reference stream while keeping the target stream fixed.
More data and training details are provided in Appendices~\ref{supp:data} and~\ref{supp:training}.

\subsection{Experimental Setup}
\label{subsec:exp_setup}

\paragraph{Baselines.}
We compare \textsc{CineDive} against representative state-of-the-art multi-shot baselines, including Native Multi-Shot Modeling (HoloCine~\citep{holocine}, MultiShotMaster~\citep{multishotmaster}, and CineTrans~\citep{cinetrans}) and a staged keyframe-to-video pipeline combining StoryDiffusion with Wan2.2-I2V~\citep{storydiffusion,wan22}.
For models supporting target conditioning, we evaluate video continuation given initial clips, assessing both internal inter-shot consistency and observed-context consistency.
For purely text-driven baselines, we perform generation from scratch across the entire sequence.

\begin{figure*}[t]
    \centering
    \includegraphics[width=0.95\linewidth]{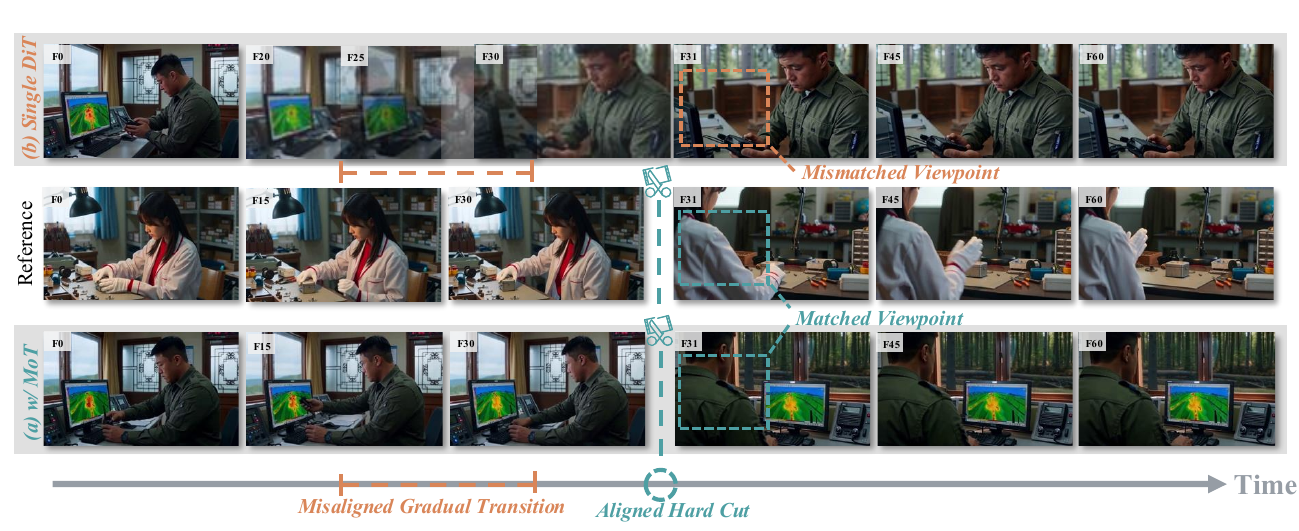}
    \caption{
        \textbf{Qualitative ablation of MoT.}
        (b) Single DiT fails to reproduce the reference's editing and viewpoints:
        shot transitions occur at incorrect times and unfold gradually rather than as hard cuts,
        while the generated viewpoints differ from those in the reference.
        In contrast, (a) (w/ MoT) faithfully captures the reference's cinematic language,
        producing aligned hard cuts and matched viewpoints.
    }
    \label{fig:ablation_mot}
\end{figure*}

\paragraph{Evaluation.}
We construct a diverse evaluation set of 100 reference cases, each containing 2--5 shots and annotated with cinematography attributes, editing relations, and shot durations.
To assess cinematic language control and overall video quality, we evaluate performance across three dimensions and further report observed-context consistency for different temporal generation modes.
\textbf{(1) Cinematic Language.}
We evaluate how well the generated multi-shot videos follow the reference cinematic language, including within-shot cinematography and cross-shot narrative pacing.
We use TransNetV2~\citep{transnet} to detect and segment shots in generated videos. For automated reference-following assessment, we employ GPT-6-Astra~\citep{gpt6astra} as the evaluator, conditioned on human-annotated exemplars and in-context visual prompts pairing reference videos with their annotations. Accordingly, we report three metrics:
\textit{(i) Cinematography Adherence (Cine. Adhere.)} measures whether generated shots reproduce the reference cinematography across 12 fine-grained categories along three axes: framing (environmental, subject-level, and local), viewpoint (low-angle, eye-level, and high-angle), and camera motion (static, approach, recede, horizontal, vertical, and compound). Order-preserving temporal Intersection-over-Union matching aligns generated and reference shot intervals, penalizing missing or superfluous shots.
\textit{(ii) Editing Relation Alignment (Edit. Align.)} measures the hit rate of pre-annotated target editing relations across eight canonical types: cut-in, cut-out, cutaway, reverse shot, reaction, eyeline, match-on-action, and angle change. 
\textit{(iii) Narrative Rhythm Consistency (Rhythm.)} evaluates temporal pacing as one minus half the $L_1$ distance between the reference and generated distributions of shot-duration proportions.
\textbf{(2) Visual Consistency.}
\textit{Intra-shot Consistency} follows VBench~\citep{vbench} and is computed within detected shots, while \textit{Inter-shot Consistency} measures the mean ViCLIP~\citep{viclip} similarity across generated shots.
\textbf{(3) Aesthetic Quality.}
We evaluate aesthetic quality using the LAION~\citep{aes} aesthetic score.
We further report \textit{Observed-context Consistency (Observed-ctx)}, which measures ViCLIP similarity between each generated shot and its annotated corresponding observed clip; methods that do not support target-observation conditioning are marked as unsupported.
(See Appendix~\ref{supp:evaluation} for more metric details.)

\begin{table}[t]
\centering

\caption{\textbf{Quantitative ablation of \textsc{CineDive} components.} The \textbf{w/o MoT} variant adapts a single DiT via supervised fine-tuning (SFT), whereas \textbf{w/o Frame-wise Timestep} relies on I2V guidance.}
\label{tab:ablation_study}
\small
\resizebox{\linewidth}{!}{%
\setlength{\tabcolsep}{5pt}
\begin{tabular}{l c c c c}
\toprule
\multirow{2}{*}{\textbf{Ablation Variant}} 
& \multicolumn{3}{c}{\textbf{Cinematic Language} $\uparrow$} 
& \multirow{2}{*}{\textbf{Consistency} $\uparrow$} \\
\cmidrule(lr){2-4}
& \textbf{Cine. Adhere.} 
& \textbf{Edit. Align.} 
& \textbf{Rhythm.} 
& \\
\midrule

w/o MoT 
& 0.688 & 0.508 & 0.579 & 0.460 \\

w/o Frame-wise Timestep 
& 0.821 & 0.714 & 0.771 & 0.442 \\

w/o Shot-Aligned Self Attention 
& 0.786 & 0.634 & 0.681 & 0.490 \\

\midrule
\rowcolor{gray!12}
\textbf{Ours} 
& \textbf{0.844} 
& \textbf{0.889} 
& \textbf{0.908} 
& \textbf{0.491} \\
\bottomrule
\end{tabular}%
}
\end{table}

\begin{figure}[t]
\centering
\includegraphics[width=\linewidth]{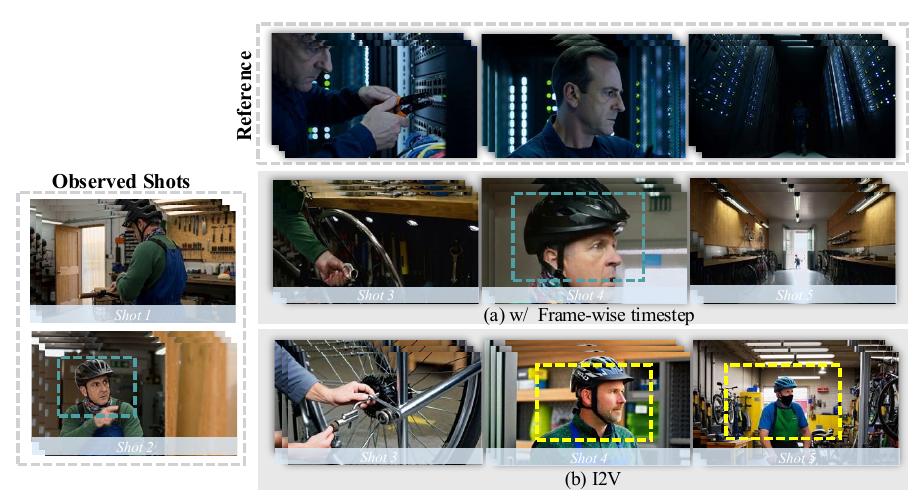}
\caption{\textbf{Qualitative ablation of frame-wise conditioning.} Given observed historical shots, we perform reference-guided multi-shot video continuation. \textcolor{customblue}{Blue} boxes highlight cross-shot consistency, while \textcolor{yellow!80!black}{yellow} boxes indicate inconsistencies.}
\label{fig:ablation_framewise}
\end{figure}

\subsection{Comparisons}

\label{subsec:comparisons}

\textbf{Qualitatively} (\textbf{Fig.~\ref{fig:qualitative_modes}}), \textsc{CineDive} consistently captures reference viewpoint and framing while strictly adhering to the target screenplay, whereas baseline methods exhibit noticeable limitations.
Specifically, yellow boxes highlight cross-shot inconsistencies across generated frames, while red boxes indicate failures to follow the reference cinematic language or screenplay text descriptions.
\textbf{Quantitatively} (\textbf{Tab.~\ref{tab:main_quantitative}}), \textsc{CineDive} achieves superior performance across cinematography adherence, editing relation alignment, and narrative rhythm.
Regarding visual consistency, while CineTrans yields a high inter-shot score, this artifact stems from its weak cinematic language understanding, which tends to repetitively generate static content across shots.
In contrast, \textsc{CineDive} achieves strong inter-shot coherence across shots with distinct framings and viewpoints without compromising reference cinematography.
Furthermore, staged keyframe-to-video baselines suffer from lower inter-shot consistency due to error accumulation across independently synthesized shot keyframes.
Finally, \textsc{CineDive} substantially outperforms competing models in observed-context consistency, demonstrating the efficacy of frame-wise timesteps for target-conditioned creation.
We further conduct a \textbf{User Study} (see Appendix~\ref{supp:results}) to assess human preferences, with results consistent with the above comparisons.

\subsection{Ablation Study}
\label{subsec:ablation}

\paragraph{MoT.}
Qualitatively (\textbf{Fig.~\ref{fig:ablation_mot}}), a single DiT under SFT struggles to capture the reference's cinematic language, producing mismatched viewpoints and temporally misaligned gradual transitions.
Without MoT, the single-stream backbone fails to reproduce the demonstrated cinematography, whereas incorporating the dedicated reference stream enables accurate reference following across framing and viewpoint.
Quantitatively (\textbf{Tab.~\ref{tab:ablation_study}}), we exploit the redundancy of DiT blocks~\citep{elastic, vap} by constructing the reference DiT from uniformly spaced layers of the target backbone, using only $1/4$ of its depth.
Replacing MoT with a single-stream shared DiT leads to noticeable performance degradation.
(See Appendices~\ref{supp:algorithm} and~\ref{supp:training} for architectural and parameter details.)

\paragraph{Frame-wise Flow Timestep.}
To evaluate the variant without frame-wise timesteps, we assess video continuation with observed content by selecting an observed frame to generate the sequence via image-to-video (I2V).
Quantitatively (\textbf{Tab.~\ref{tab:ablation_study}}), relying solely on I2V leads to a noticeable performance degradation.
Qualitatively (\textbf{Fig.~\ref{fig:ablation_framewise}}), while the I2V baseline exhibits clear inconsistencies with the observed footage, our frame-wise flow timestep modulation allows arbitrary initial footage to be flexibly inserted, seamlessly guiding video continuation and synthesis without visual discontinuities while adhering to the reference cinematic language.
We further analyze frame-wise conditioning through three
ablations (\textbf{Tab.~\ref{tab:framewise_inference}}).
(i) Shared-timestep conditioning with per-step history clamping
yields lower consistency and rhythm, showing that retaining
historical latents alone is insufficient.
(ii) Providing the full historical prefix rather than a single
frame improves consistency with observed content while
maintaining comparable visual quality.
(iii) Increasing the observation multiplier $m_{\mathrm{obs}}$
provides no clear quality gain, while larger values degrade rhythm.
We therefore use $m_{\mathrm{obs}}=0$ by default.

\begin{table}[t]
\centering

\caption{
    \textbf{Quantitative analysis of frame-wise conditioning variants.}
    ($\uparrow$: higher is better for all metrics.)
}
\label{tab:framewise_inference}
\small
\setlength{\tabcolsep}{3pt}
\resizebox{0.95 \columnwidth}{!}{%
\begin{tabular}{lccccc}
\toprule
\raisebox{0.8ex}{\textbf{Setting}}
& \raisebox{0.8ex}{\textbf{Rhythm.}}
& \shortstack{\textbf{Intra}\\\textbf{Consis.}}
& \shortstack{\textbf{Inter}\\\textbf{Consis.}}
& \shortstack{\textbf{Observed-ctx}\\\textbf{Consis.}}
& \raisebox{0.8ex}{\textbf{Aes.}} \\
\midrule
(i) Shared timestep with clamping
& 0.463 & 0.744 & 0.431 & 0.426 & 4.85 \\
(ii) Single observed frame
& 0.939 & 0.780 & 0.443 & 0.543 & 5.02 \\
(iii) $m_{\mathrm{obs}}=0.2$
& 0.939 & 0.778 & 0.423 & 0.567 & 5.05 \\
\phantom{(iii) }$m_{\mathrm{obs}}=0.5$
& 0.652 & 0.773 & 0.446 & 0.553 & 5.02 \\
\midrule
\rowcolor{gray!12}
\textbf{Ours} 
& \textbf{0.940} & \textbf{0.794} & \textbf{0.452}
& \textbf{0.570} & \textbf{5.06} \\
\bottomrule
\end{tabular}%
}
\end{table}

\paragraph{Shot-Aligned Self Attention.}
As shown in \textbf{Tab.~\ref{tab:ablation_study}}, applying the shot-aligned mask $\mathbf{M}$ eliminates interference from non-corresponding reference shots, markedly boosting both cinematography adherence and editing relation alignment. This confirms that restricting target shots to attend strictly to their corresponding reference counterparts enforces precise shot-to-shot directorial alignment.

\section{Conclusion}
\label{sec:conclusion}

In this paper, we presented \textsc{CineDive}, a unified framework for reference-guided multi-shot video creation. By combining a MoT architecture with frame-wise flow timestep conditioning, \textsc{CineDive} captures holistic cinematic language and flexibly handles versatile creation modes. 
Extensive evaluations confirm its state-of-the-art performance in cinematic adherence, narrative pacing, and cross-shot coherence.

\section*{LLM Usage Statement}
We used LLMs for synthetic data generation,
dataset cleaning and reformatting, and manuscript
translation and language editing. 
All AI-assisted materials were checked by the authors,
who take full responsibility for the final content,
scientific claims, and reported results.

{
    \small
    \bibliographystyle{ieeenat_fullname}
    \bibliography{main}
}

% Appendix to main.tex. Citations share the main bibliography.
\onecolumn
\appendix
\setcounter{figure}{0}
\setcounter{table}{0}
\setcounter{equation}{0}
\setcounter{procedure}{0}
\renewcommand{\theHfigure}{appendix.\arabic{figure}}
\renewcommand{\theHtable}{appendix.\arabic{table}}
\renewcommand{\theHequation}{appendix.\arabic{equation}}
\renewcommand{\thefigure}{S\arabic{figure}}
\renewcommand{\thetable}{S\arabic{table}}
\renewcommand{\theprocedure}{S\arabic{procedure}}
\renewcommand{\theequation}{S\arabic{equation}}
\pdfbookmark[1]{Appendix}{cinedive-appendix}
{\centering\Large\bfseries Appendix\par}\bigskip
\noindent\begin{minipage}[t]{\dimexpr(\textwidth-\columnsep)/2\relax}
\noindent\textbf{Overview}\par\smallskip
{\raggedright
\noindent\hyperref[supp:algorithm]{\textbf{\ref*{supp:algorithm}. Training and Inference Procedure}}\par
\noindent Algorithm~\ref{alg:cinedive} outlines frame-wise LoRA adaptation,
reference-stream training, and shot-aligned inference.\par\smallskip

\noindent\hyperref[supp:data]{\textbf{\ref*{supp:data}. Dataset Construction and Example}}\par
\noindent We describe paired video synthesis, filtering, and screenplay
annotation, with a worked example of a four-shot directorial template.\par\smallskip

\noindent\hyperref[supp:training]{\textbf{\ref*{supp:training}. Training Configuration}}\par
\noindent We list the backbone, optimizer settings, training schedule,
batch size, and compute budget.\par\smallskip

\noindent\hyperref[supp:evaluation]{\textbf{\ref*{supp:evaluation}. Evaluation Protocols}}\par
\noindent We explain how we score cinematography, editing, rhythm, and
visual quality, and describe the shot evaluator and frame-wise ablations.\par\smallskip

\noindent\hyperref[supp:results]{\textbf{\ref*{supp:results}. Human Preferences and Qualitative Results}}\par
\noindent We report user preferences and show how one reference
guides an upside-down reflection viewpoint.\par
}

\section{Training and Inference Procedure}
\label{supp:algorithm}

Algorithm~\ref{alg:cinedive} summarizes the two training stages and the
inference procedure in the main paper. Let $\mathcal V^r$ be the reference
video, $\mathcal P=\{p_0,\ldots,p_N\}$ the target screenplay, and
$\mathcal O=\{(f,\mathbf{x}_f): f\in\Omega\}$ the observed target frames.
The reference caption conditions the reference stream. Each target shot
attends to the story synopsis $p_0$ and its own shot description $p_i$.\par

\medskip
\noindent\textbf{Reference stream and shot-aligned attention.}
The reference stream uses 10 of the 40 blocks in the target DiT,
at zero-based indices $\{0,4,8,\ldots,36\}$. At those blocks,
the streams retain separate AdaLN, text cross-attention, and FFNs.
Joint self-attention concatenates the projected queries, keys, and
values and applies the following mask to query $q$ and key $k$:\par
\begin{equation}
M_{qk}=
\begin{cases}
0, & q\in\mathcal V^t_i,\quad k\in\mathcal V^t\cup\mathcal V^r_i,\\
0, & q\in\mathcal V^r_i,\quad k\in\mathcal V^r\cup\mathcal V^t_i,\\
-\infty, & \text{otherwise}.
\end{cases}
\label{eq:supp-mask}
\end{equation}
This preserves sequence-wide attention within each stream and limits
cross-stream attention to the corresponding shot.\par
\end{minipage}\hfill
\begin{minipage}[t]{\dimexpr(\textwidth-\columnsep)/2\relax}
\hrule\smallskip
\captionsetup{hypcap=false,labelfont=bf,singlelinecheck=false,skip=\smallskipamount}
\captionof{procedure}{\textbf{\suppmodel{} training and inference.}}
\label{alg:cinedive}
\hrule
{\small
\begin{algorithmic}[1]
\Require Backbone $\Theta_0$, paired videos, flow scheduler.
\Statex \textbf{Generation input:} $(\mathcal V^r,c^r,\mathcal P,\mathcal O)$.
\Ensure Trained streams $(\Theta_t,\Theta_r)$ and output video $\mathcal V^t$.

\algorithmstage{Stage I. Frame-wise adaptation via LoRA}
\State Initialize $\Theta_t$ from $\Theta_0$ with LoRA adapters.
\For{each training iteration}
  \State Sample $(\mathcal V^t,\mathcal P)$ and $\Omega$ (possibly empty).
  \State Set $m_f=0$ on $\Omega$ and $m_f=1$ elsewhere.
  \State Sample $t\sim\mathcal U(0,1)$ and set $t_f=m_f t$.
  \State Sample $\boldsymbol\epsilon_f\sim\mathcal N(\mathbf 0,\mathbf I)$ and form
  \Statex\hspace{\algorithmicindent}
    $\mathbf z_{t,f}=\alpha(t_f)\mathbf z_f^0+\sigma(t_f)\boldsymbol\epsilon_f$.
  \State Compute frame-wise AdaLN parameters:
  \Statex\hspace{\algorithmicindent}
    $(\mathbf b_f,\mathbf s_f,\mathbf g_f)=\operatorname{Proj}(\operatorname{TEmbed}(t_f))$.
  \State Update LoRA with $\suppflowloss$ on unobserved frames.
\EndFor

\algorithmstage{Stage II. MoT reference stream training}
\State Initialize $\Theta_r$ from uniformly spaced $\Theta_t$ blocks.
\Statex Freeze $\Theta_t$.
\For{each training iteration}
  \State Sample aligned $(\mathcal V^r,\mathcal V^t)$ and their text.
  \State Encode clean $\mathbf z^r$ and condition on $t_{\mathrm{ref}}$.
  \State Build $\mathbf M$ using Eq.~\eqref{eq:supp-mask}.
  \State At each interaction block $l$, compute
  \Statex\hspace{\algorithmicindent}
    $\begin{aligned}[t]
        \mathbf A_l &= \operatorname{Attention}(
          [\mathbf Q_l^t;\mathbf Q_l^r], [\mathbf K_l^t;\mathbf K_l^r],\,\\
        &\quad [\mathbf V_l^t;\mathbf V_l^r];\mathbf M).
      \end{aligned}$
  \State Update $\Theta_r$ with $\suppflowloss$ on unobserved frames.
\EndFor

\algorithmstage{Inference. Reference-guided generation}
\Function{Generate}{$\mathcal V^r,c^r,\mathcal P,\mathcal O$}
  \State Encode the reference and observed content.
  \Statex\hspace{\algorithmicindent} Initialize unobserved latents with noise.
  \For{$k=K,K-1,\ldots,1$}
    \State Set $t_{k,f}=m_ft_k$ and compute AdaLN.
    \State Predict velocity using shot-aligned MoT.
    \Statex\hspace{\dimexpr\algorithmicindent*2\relax} Take a flow-solver step.
    \State Keep latents with $m_f=0$ clean.
  \EndFor
  \State \Return $\mathcal V^t$ decoded from the final latents.
\EndFunction
\end{algorithmic}
}
\hrule

\medskip
\noindent
The reference latent receives no noise injection.
The fixed $t_{\mathrm{ref}}$, taken from the final scheduler timestep,
is used for reference feature modulation.\par
\end{minipage}\par

\twocolumn[{\begin{minipage}{\textwidth}
\centering
\captionsetup{hypcap=false}\captionof{table}{\textbf{Illustrative four-shot reference--target pairing.}
The reference supplies a shared four-shot structure and cinematography,
while the target screenplay specifies the tea-house narrative.}
\label{tab:director-template}
\small
\renewcommand{\arraystretch}{1.18}
\setlength{\tabcolsep}{6pt}
\begin{tabularx}{\linewidth}{
  >{\raggedright\arraybackslash}p{0.97in}
  *{4}{>{\raggedright\arraybackslash}X}}
\toprule
\multicolumn{5}{p{\dimexpr\linewidth-2\tabcolsep\relax}}{%
  \cellcolor{suppblue}\color{white}\bfseries Directorial template: Low-angle eyeline reveal} \\
\multicolumn{5}{p{\dimexpr\linewidth-2\tabcolsep\relax}}{%
  \cellcolor{softblue}\textbf{Story synopsis ($p_0$).}
  A tea master in a quiet tea house notices that the kettle has stopped
  whistling, picks up a folded note, and walks toward the courtyard.} \\
\midrule
\rowcolor{softblue}
\textbf{Shot description} &
\textcolor{suppblue}{\textbf{$p_1$ Establishing}} &
\textcolor{suppblue}{\textbf{$p_2$ Eyeline cut}} &
\textcolor{suppblue}{\textbf{$p_3$ Reaction}} &
\textcolor{suppblue}{\textbf{$p_4$ Wide reveal}} \\
\midrule
\textbf{Framing} & Subject-level & Local & Local & Environmental \\
\rowcolor{softblue!40}
\textbf{Viewpoint} & Low-angle & Eye-level & Eye-level & High-angle \\
\textbf{Camera motion} & Static & Approach & Static & Recede \\
\rowcolor{softblue!40}
\textbf{Incoming edit} & --- & Eyeline & Reaction & Angle change \\
\textbf{Narrative function} &
Establishes the tea master's position in the room. &
Cuts to the kettle along the character's eyeline. &
Returns to the tea master, who picks up the note. &
Reveals the courtyard as the character walks out. \\
\midrule
\rowcolor{softblue}
\textbf{Reference video} &
\multicolumn{4}{p{\dimexpr\linewidth-0.97in-4\tabcolsep\relax}}{%
  $\mathcal V^r$ supplies the four-shot structure, camera behavior,
  relative shot timing, and the three editing relations.} \\
\rowcolor{softblue}
\textbf{Target video} &
\multicolumn{4}{p{\dimexpr\linewidth-0.97in-4\tabcolsep\relax}}{%
  $\mathcal V^t$ instantiates the shared template in a different setting,
  following the target screenplay $\mathcal P=\{p_0,p_1,p_2,p_3,p_4\}$.} \\
\bottomrule
\end{tabularx}\par\medskip
\end{minipage}
}]
\raggedbottom

\section{Dataset Construction and Example}
\label{supp:data}

The training set contains approximately 50,000 reference--target pairs,
with two to five shots per video. All videos are resampled to
$832\times480$ pixels (width $\times$ height) at 16 frames per second.

\paragraph{Reference selection.}
We select cinematic sequences from MovieBench~\citep{moviebench} and
segment them at shot boundaries. Each reference provides a sequence of
shot durations, cinematographic attributes, and editing relations.

\paragraph{Paired target synthesis and filtering.}
We use Seedance 2.0~\citep{seedance20} to synthesize a target sequence with
different subjects, actions, and settings while retaining the reference's
shot structure, camera behavior, and editing relations. We filter pairs
with inconsistent cut boundaries, severe artifacts, or reference
identity leakage.

\paragraph{Screenplay annotation.}
Qwen3-VL~\citep{qwen3} annotates each video with a story synopsis $p_0$
and one description $p_i$ per shot. The synopsis describes the full
sequence, and each shot description specifies the content at its
corresponding temporal position.

\subsection{Four-Shot Directorial Template}
Table~\ref{tab:director-template} illustrates a low-angle eyeline reveal
with four shots and three inter-shot transitions. It links the target
screenplay to the framing, viewpoint, camera motion, and editing
functions shared by the two streams. The full editing taxonomy includes
cut-in, cut-out, cutaway, reverse shot, reaction, eyeline, match-on-action,
and angle change.

\section{Training Configuration}
\label{supp:training}

We initialize the target stream from a pretrained 14B multi-shot DiT based
on Wan2.2~\citep{wan22,holocine}. The 10-block reference stream adds
approximately 3.5B parameters. Stage I adapts only the target LoRA parameters.
Stage II optimizes the reference stream with the target stream frozen.

The training configuration includes high- and low-noise refinement and
approximately 6,000 optimization steps in total. Training uses 64 NVIDIA
H100 GPUs with 80~GB of memory each. The reported global batch size is 32,
with four gradient-accumulation steps. We use AdamW with a constant learning
rate of $10^{-5}$ and weight decay of $10^{-4}$. The flow-matching loss
is applied to unobserved target frames.

\section{Evaluation Protocols}
\label{supp:evaluation}

\subsection{Cinematic Language Metrics}

We use TransNetV2~\citep{transnet} to segment generated videos into shots.
Let $K$ and $N$ be the numbers of reference and generated shots, respectively.

\textbf{Cinematography adherence (Cine. Adhere.).}
We align reference and generated shot intervals on normalized timelines by
order-preserving temporal intersection-over-union matching. For the
cinematographic attribute being scored, let $C$ denote the number of
matched shots with a correct label. Following the evaluation in the main
paper, extra and missing shots are penalized through
\begin{equation}
s = \frac{C}{\max(K,N)}\cdot\frac{\min(K,N)}{\max(K,N)}.
\end{equation}
Scores are averaged across cases with weights proportional to the number
of reference shots, $\sum_i K_i s_i/\sum_i K_i$.

\textbf{Editing relation alignment (Edit. Align.).}
Let $T$ be the number of pre-annotated target editing relations and let
$a_j$ equal 1 if relation $j$ is preserved at its aligned generated
shot boundary, and 0 otherwise. A relation with no aligned boundary has
$a_j=0$ and remains in the denominator. The case score is
\begin{equation}
s_{\mathrm{edit}}=
\begin{cases}
\frac{1}{T}\sum_{j=1}^{T} a_j, & N=K,\\
0, & N\ne K.
\end{cases}
\end{equation}
Shot-count mismatches remain in the evaluation.

\textbf{Narrative rhythm consistency (Rhythm).}
Let $p_j$ and $q_j$ denote the proportions of total duration occupied by
shot $j$ in the reference and generated videos. The case score is
\begin{equation}
s_{\mathrm{rhythm}}=
\begin{cases}
1-\dfrac{1}{2}\displaystyle\sum_{j=1}^{K}|q_j-p_j|, & N=K,\\
0, & N\ne K.
\end{cases}
\end{equation}
The reported rhythm score is the mean over evaluation cases.

\subsection{Shot Attribute Evaluator}

We sample three frames per detected shot at 20\%, 50\%, and 80\% of its
duration and pass them to GPT-6-Astra~\citep{gpt6astra} to classify three
cinematographic attributes. The prompt includes human-annotated
demonstrations of the rubric. None of the evaluation cases appears among
these demonstrations. We use the following categories.

\begin{itemize}
  \setlength{\itemsep}{1pt}
  \item \textbf{Framing.} Environmental, subject-level, or local.
  \item \textbf{Viewpoint.} Low-angle, eye-level, or high-angle.
  \item \textbf{Camera motion.} Static, approach, recede, horizontal,
    vertical, or compound. Unclassifiable motion can be marked unknown.
\end{itemize}

The viewpoint rubric uses camera perspective cues. A slightly elevated
view of a seated subject is classified as eye-level unless image
geometry shows a meaningful downward tilt. A tabletop close-up with a
visible downward view of the work surface is high-angle, while a near-horizontal
view is eye-level. For subject-dependent attributes, isolated objects
or hands can be marked not applicable. Framing is determined by the
overall composition even when foreground objects partially occlude the subject.

\newpage
\subsection{Visual Consistency and Aesthetic Quality}

\textbf{Intra-shot consistency} follows VBench~\citep{vbench} within detected shots.
\textbf{Inter-shot consistency} is the mean ViCLIP~\citep{viclip} similarity across generated shots.
\textbf{Observed-context consistency} uses ViCLIP similarity between a
generated shot and its annotated corresponding observed clip.
\textbf{Aesthetic quality} is evaluated using the LAION aesthetic predictor~\citep{aes}.

\subsection{Frame-Wise Conditioning Ablations}
\label{supp:framewise}

The inference ablations in the main paper vary how the target history
and its timestep are supplied. In the shared-timestep setting, target
frames receive a common timestep and observed latents are clamped at
each denoising step. The single-frame setting reduces the observation to
one frame. The observation-multiplier settings use the full observed
prefix and set $m_{\mathrm{obs}}$ to 0.2 or 0.5 for its frames. The
default setting uses the full prefix with $m_{\mathrm{obs}}=0$.

\section{Human Preferences and Qualitative Results}
\label{supp:results}

\subsection{User Study}

We asked 30 researchers and creators in computer vision and generative AI
to compare videos from 20 randomly selected creation cases. We randomized
the order of the two videos in each comparison. Participants judged each
pair on cinematography match, cross-shot coherence, narrative pacing, and
visual quality. As shown in Fig.~\ref{fig:preferences}, \suppmodel{} received
the largest share of preferences on all four criteria. Its highest shares
were for narrative pacing (44.3\%) and cinematography match (42.2\%).

\subsection{Additional Qualitative Example}

In Shot~1 of Fig.~\ref{fig:supp-qualitative}, the reference frames the ship
entirely through its upside-down reflection on the water. Given this single
reference video, \suppmodel{} reproduces the viewpoint for a sea stack and
follows the reference's progression to a wider sea-level view and an
extreme close-up of a rock opening. This example suggests that \suppmodel{} can
use a single in-context demonstration to generalize to viewpoints rarely
seen during training.

\onecolumn
\noindent\begin{minipage}{\textwidth}
\centering
\preferencepanel{(a) Cinematography match}{7.2}{4.8}{20.5}{25.3}{42.2}
\hfill
\preferencepanel{(b) Cross-shot coherence}{8.1}{17.4}{16.8}{19.4}{38.3}
\par\smallskip
\preferencepanel{(c) Narrative pacing}{5.5}{6.4}{25.2}{18.6}{44.3}
\hfill
\preferencepanel{(d) Visual quality}{16.2}{18.4}{14.1}{15.6}{35.7}
\captionsetup{hypcap=false}\captionof{figure}{Human preference by criterion. SD+I2V denotes StoryDiffusion
  with Wan2.2-I2V, CT denotes CineTrans, MSM denotes MultiShotMaster,
  and HC denotes HoloCine. Ours denotes \suppmodel{}.}
\label{fig:preferences}
\end{minipage}
\par\bigskip
\noindent\begin{minipage}{\textwidth}
\centering
\includegraphics[width=\linewidth]{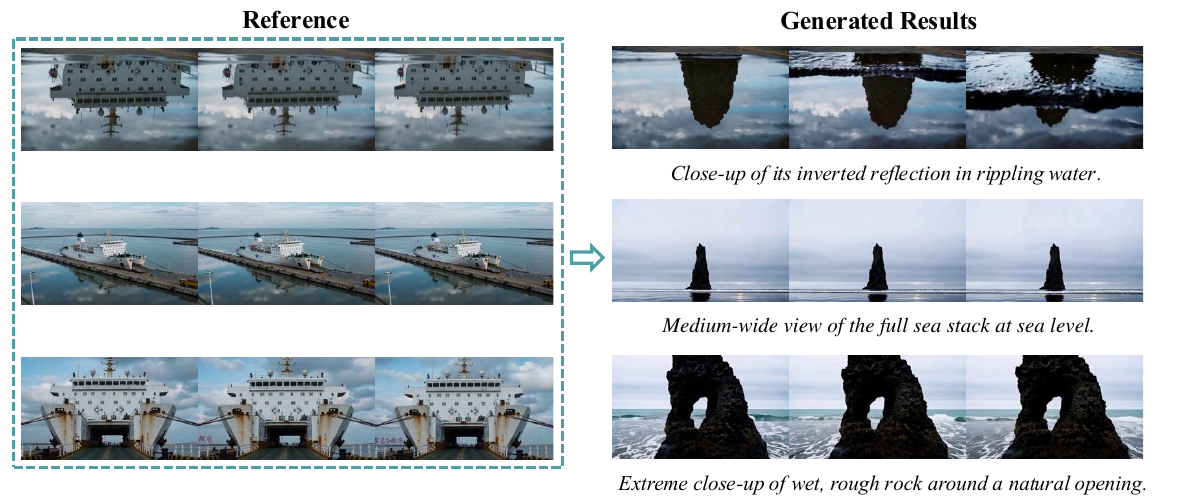}
\captionsetup{hypcap=false}\captionof{figure}{\textbf{Uncommon viewpoint transfer.}
Shot~1 (top) preserves the reference's inverted water-reflection viewpoint.}
\label{fig:supp-qualitative}
\end{minipage}

\end{document}